\documentclass[conference]{IEEEtran}
\usepackage{times}

\usepackage[numbers,sort&compress]{natbib}
\usepackage{multicol}

\usepackage{amsmath}
\usepackage{amssymb}
\usepackage{mathtools}
\usepackage{bm}

\usepackage{microtype}

\usepackage{xcolor}
\usepackage{colortbl}
\definecolor{gblue}{HTML}{1A73E8}     %
\definecolor{gred}{HTML}{D93025}      %
\definecolor{gyellow}{HTML}{E37400}   %
\definecolor{ggreen}{HTML}{1E8E3E}    %
\definecolor{gpurple}{HTML}{9334E6}   %
\definecolor{ggrey}{HTML}{5F6368}     %
\colorlet{linkcol}{gblue}

\usepackage{graphicx}
\usepackage{adjustbox}
\usepackage{tikz}
\makeatletter
\let\MYcaption\@makecaption
\makeatother
\usepackage[font=footnotesize]{subcaption}
\makeatletter
\let\@makecaption\MYcaption
\makeatother

\usepackage{booktabs}
\usepackage{multirow}
\usepackage{tabularx}
\usepackage{makecell}

\let\labelindent\relax %
\usepackage{enumitem}
\usepackage{tcolorbox}
\usepackage{verbatim}
\usepackage{pifont}
\usepackage[ruled,vlined,linesnumbered]{algorithm2e}

\usepackage[bookmarks=true,colorlinks=true,allcolors=linkcol]{hyperref}
\usepackage[capitalize,noabbrev]{cleveref}

\def\1{\bm{1}}

\DeclareMathAlphabet{\mathsfit}{\encodingdefault}{\sfdefault}{m}{sl}
\SetMathAlphabet{\mathsfit}{bold}{\encodingdefault}{\sfdefault}{bx}{n}

\tcbuselibrary{skins,breakable}
\newtcolorbox{findingbox}{enhanced,breakable,frame hidden,colback=gred!6,borderline west={3pt}{0pt}{gred},sharp corners,boxsep=0pt,left=12pt,right=10pt,top=8pt,bottom=8pt,before skip=12pt,after skip=12pt}
\newtcolorbox{notebox}{enhanced,breakable,frame hidden,colback=gblue!6,borderline west={3pt}{0pt}{gblue},sharp corners,boxsep=0pt,left=12pt,right=10pt,top=8pt,bottom=8pt,before skip=12pt,after skip=12pt}
\newtcolorbox{tipbox}{enhanced,breakable,frame hidden,colback=ggreen!6,borderline west={3pt}{0pt}{ggreen},sharp corners,boxsep=0pt,left=12pt,right=10pt,top=8pt,bottom=8pt,before skip=12pt,after skip=12pt}
\newtcolorbox{warnbox}{enhanced,breakable,frame hidden,colback=gyellow!6,borderline west={3pt}{0pt}{gyellow},sharp corners,boxsep=0pt,left=12pt,right=10pt,top=8pt,bottom=8pt,before skip=12pt,after skip=12pt}

\tcbuselibrary{listings}
\newcommand{\boxfont}{\fontsize{9}{11}\selectfont}
\newtcblisting{promptbox}[1][]{%
  enhanced, listing only, breakable, frame hidden, width=\linewidth,
  colback=gblue!6, borderline west={3pt}{0pt}{gblue},
  sharp corners, boxsep=0pt,
  left=12pt, right=10pt, top=8pt, bottom=8pt, before skip=12pt, after skip=12pt,
  before upper={\def\promptlabel{#1}\ifx\promptlabel\empty\else{\sffamily\bfseries\color{gblue}#1}\par\smallskip\fi},   %
  listing options={basicstyle=\ttfamily\boxfont, escapeinside={(*}{*)}},
}

\newtcolorbox{transcriptbox}{%
  enhanced, breakable, frame hidden,
  colback=ggreen!6, borderline west={3pt}{0pt}{ggreen},
  sharp corners, boxsep=0pt, fontupper=\ttfamily\boxfont, halign upper=flush left,   %
  left=12pt, right=10pt, top=6pt, bottom=8pt, before skip=12pt, after skip=12pt,
}

\hypersetup{
    colorlinks=true,
    linkcolor=linkcol,
    citecolor=linkcol,
    urlcolor=linkcol,
    pdfborderstyle={},
    pdfborder={0 0 0}
}

\makeatletter
\newcommand\cardaffil[2]{\@namedef{card@inst@#1}{#2}}
\newcount\card@n \newcount\card@cols \newdimen\card@wd
\newcommand\carda[3]{%
  \parbox[t]{\card@wd}{\raggedright\sffamily
    {\fontsize{10}{12}\selectfont\strut#3\ifx\relax#2\relax\else\smash{\textsuperscript{\sffamily\color{ggrey}#2}}\fi\par}%
    {\fontsize{8}{10}\selectfont\color{ggrey}\strut\ifx\relax#1\relax\else\@nameuse{card@inst@#1}\fi\par}}%
  \global\advance\card@n 1
  \ifnum\card@n=\card@cols \global\card@n=0 \par\vspace{5pt}\noindent\fi}
\newcommand\authorcards[2]{\par{\card@cols=#1 \card@wd=\dimexpr\linewidth/#1\relax \global\card@n=0
  \setlength\parskip{0pt}\setlength\lineskip{0pt}\setlength\lineskiplimit{0pt}\setlength\parindent{0pt}\noindent#2\par}}
\makeatother

\colorlet{perfhue}{gblue}
\colorlet{perf0}{white}
\colorlet{perf10}{perfhue!12}
\colorlet{perf20}{perfhue!22}
\colorlet{perf30}{perfhue!33}
\colorlet{perf40}{perfhue!44}
\colorlet{perf50}{perfhue!55}
\colorlet{perf60}{perfhue!66}
\colorlet{perf70}{perfhue!77}
\colorlet{perf80}{perfhue!88}

\newcommand{\RN}[1]{%
	\textup{\lowercase\expandafter{\it \romannumeral#1}}%
}

\newcommand{\std}[1]{\,{\tiny $\pm$ #1}}       %

\SetKwInput{KwInput}{Input}
\SetKwInput{KwOutput}{Output}
\DontPrintSemicolon

\SetKwComment{Comment}{\color{ggreen}\# }{}

\SetKwProg{Function}{def}{:}{}

\SetKwProg{For}{for}{:}{}
\SetKwProg{If}{if}{:}{}

\begin{document}

\title{Explicit Contact Fields: Cross-Sensor Tactile Representation without a Shared Latent Space}

\author{\IEEEauthorblockN{Jingxuan Kang\textsuperscript{1}, Dongyuan Zheng\textsuperscript{2}, and Guanqun Cao\textsuperscript{2,$\dagger$}}\IEEEauthorblockA{\textsuperscript{1}Imperial College London, UK\quad \textsuperscript{2}University of the West of England, Bristol, UK\\ \textsuperscript{$\dagger$}Corresponding author: guanqun.cao@uwe.ac.uk}}

\maketitle

\begin{abstract}
Tactile sensors differ in transduction mechanism and output format, leaving perception models trained on one sensor unusable on another.
Existing methods either learn a shared latent space or translate signals between sensors, and they often require paired presses or large-scale pretraining.
Heterogeneous sensors, however, already share a physically defined quantity: contact geometry.
We introduce Explicit Contact Fields (ECF), which represent contact geometry over a 2D domain shared by all sensors.
Each sensor learns its own field estimator, which predicts the field from native signals, and its own renderer, which reconstructs those signals from the field.
The contact field thus serves as a common interface: once a new sensor learns to predict it, the sensor directly reuses existing downstream models such as classifiers and translates to other sensors through their renderers, without paired data or large-scale pretraining.
Across UniTac, Touch2Touch, and GenForce, covering camera-based sensors and taxel arrays, ECF outperforms prior methods in both adaptation to unseen sensors and cross-sensor translation.
\end{abstract}

\IEEEpeerreviewmaketitle

\section{Introduction}
\label{sec:intro}

Tactile sensors differ widely in how they measure contact.
Camera-based sensors image elastomer deformation, either directly (e.g., GelSight and DIGIT)~\citep{yuan2017gelsight, lambeta2020digit} or through the displacement of embedded markers (e.g., TacTip)~\citep{wardcherrier2018tactip}, while taxel arrays measure three-axis forces at discrete sites (e.g., uSkin and PapillArray)~\citep{tomo2018uskin, khamis2018papillarray}.
Because these raw signals have incompatible formats, perception models remain tied to the hardware used during training.
Reusing downstream models across sensors requires either a representation shared across tactile sensors or a translation between their signals.

\begin{figure*}[t]
  \centering
  \includegraphics[width=\textwidth]{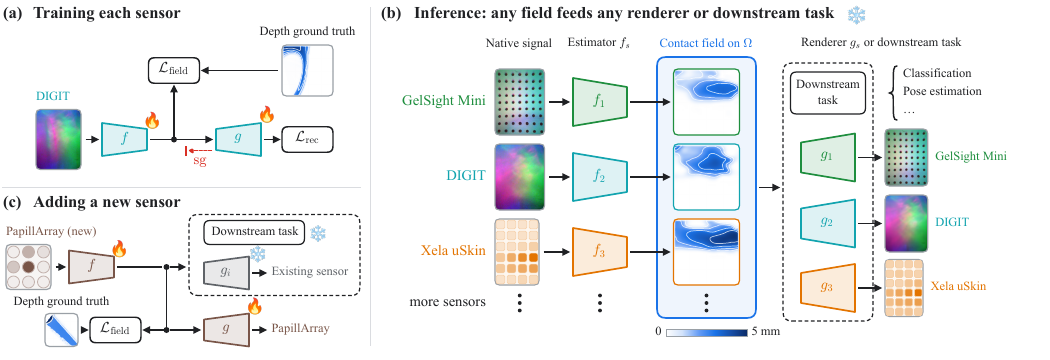}
  \caption{\textbf{Explicit Contact Fields (ECF).} (a)~Each sensor trains its own field estimator $f$ with $\mathcal{L}_{\mathrm{field}}$ against ground-truth depth, and its own renderer $g$ with $\mathcal{L}_{\mathrm{rec}}$ on the predicted field behind a stop-gradient (sg). (b)~At inference, each estimator maps native signals to a contact field over the shared domain $\Omega$, which any renderer or frozen downstream model reads; composing the estimator of one sensor with the renderer of another translates signals between them. (c)~A new sensor, here PapillArray, trains only its own estimator and renderer, and its field is read by existing downstream models and renderers, which stay frozen. Flames mark modules that are trained, and snowflakes mark frozen ones.}
  \label{fig:overview}
\end{figure*}

Most cross-sensor methods learn this shared representation as a latent space, and others translate signals directly between sensors.
Multi-sensor pretrained backbones such as T3, AnyTouch, and HTT initialize features for fine-tuning~\citep{zhao2024t3, feng2025anytouch, bi2026htt}, but they depend on millions of external samples.
Latent alignment methods~\citep{hou2025unitacnv, park2026tactx} rely on paired presses, in which the same contact is applied to two sensors, so adding a sensor requires recording new contacts with an existing sensor.
UniTac-VAE avoids such pairing by aligning each sensor to the latent space of a frozen depth autoencoder~\citep{hou2026unitacvae}, but compressing geometry into a low-dimensional vector discards spatial structure.
Among signal translation methods, Touch2Touch also trains on paired presses~\citep{rodriguez2024touch2touch}.
T2D2 translates without pairing through explicit depth images~\citep{rodriguez2025crosssensor}, but it defines depth in each camera's frame, so it depends on per-sensor camera calibration and excludes taxel arrays, which have no camera.

Although their transduction mechanisms differ, tactile sensors with a compliant contact surface all respond to local surface geometry in the contact region, and this contact geometry is the information heterogeneous sensors have in common.
Prior methods either keep this geometry in the frame of each sensor or route it through a learned latent space or geometric prior, which they consider necessary to bridge incompatible formats and the gap from sparse to dense signals~\citep{hou2026unitacvae}.
Our key observation is that contact geometry needs no learned intermediary: defined over a 2D domain shared by all sensors, it can be estimated by each sensor independently with a network that preserves the spatial layout of its own sensing elements.

In this paper, we introduce \emph{Explicit Contact Fields} (ECF), which represent contact geometry over a 2D domain shared by all sensors (\Cref{fig:overview}).
Each sensor trains its own field estimator, which predicts the contact field from native signals, and its own renderer, which reconstructs native signals from the field.
The contact field thus serves as a common interface: once a new sensor learns to predict it from a few of its own labeled contacts, existing downstream models apply to the new sensor without retraining or large-scale pretraining.
Composing the field estimator of one sensor with the renderer of another translates signals between them without paired data.

We evaluate on UniTac, Touch2Touch, and GenForce, which cover camera-based sensors with gel, dome, and marker surfaces and three-axis taxel arrays~\citep{rodriguez2024touch2touch, hou2026unitacvae, chen2026genforce}.
On sensors held out from the UniTac benchmark and adapted with 256 labeled contacts, an object classifier trained only on the other sensors reaches 64.4\% accuracy over four objects with ECF, against 52.1\% for HTT and 48.8\% for UniTac-VAE.
Compared with the paired translation models of Touch2Touch and GenForce, translation through the contact field lowers pose error from 4.26$^\circ$ to 3.03$^\circ$ and force error from 1.329~N to 1.111~N.

In summary, our contributions are:
\begin{itemize}
\item We introduce ECF, a representation of contact geometry over a 2D domain shared by all sensors, through which a new sensor reuses existing downstream models and translates to other sensors without paired data.
\item We show that each sensor estimates the contact field directly from its own signals once the spatial layout of its sensing elements is preserved, without a learned latent space or pretrained prior.
\item Across camera-based sensors and taxel arrays on three benchmarks, ECF outperforms prior methods in adaptation to unseen sensors and in translation.
\end{itemize}

\section{Related Work}
\label{sec:related-work}

\paragraph{Shared latent representations across tactile sensors}
Most cross-sensor tactile methods encode every sensor into a learned latent space.
Pretrained backbones learn this space from large real or simulated tactile datasets~\citep{zhao2024t3, higuera2024sparsh, feng2025anytouch, gupta2025sitr, bi2026htt}, and generalist tactile policies extend it to thousands of hours of demonstrations~\citep{yuan2026ftp1}.
Alignment methods instead use paired presses across sensors~\citep{rodriguez2025contrastive, hou2025unitacnv, chen2026uniforce, park2026tactx} or align each sensor to the latent space of a frozen depth autoencoder~\citep{hou2026unitacvae}.
More broadly, cross-modality transfer aligns the data of a new modality to the representation of a model pretrained on another modality~\citep{ma2024mona, cai2024pare}.
Methods that include taxel arrays flatten their signals~\citep{hou2025unitacnv, hou2026unitacvae} or tokenize them over time~\citep{bi2026htt}, discarding the layout of the sensing elements, while others encode the array grid with a CNN but compress it into a single vector~\citep{park2026tactx, yuan2026ftp1}.
In each case the shared space is defined through training rather than by a physical quantity.
ECF instead fixes the shared space by a physical quantity, so that each sensor is added using only its own data.

\paragraph{Explicit contact geometry}
Camera-based tactile sensors measure contact geometry directly, reconstructing a height map of the indented surface by photometric stereo~\citep{yuan2017gelsight}.
Tactile simulators work in the opposite direction and render sensor images from the depth by which an object penetrates the gel~\citep{si2022taxim}, and Tacmap uses such a penetration depth map to align simulated and real signals of one sensor~\citep{su2026tacmap}.
SuperMag reconstructs contact shape for a magnetic sensor, supervised by depth from a co-designed camera-based sensor~\citep{hou2025supermag}.
These works define contact geometry for one sensor or one sensor family.
ECF uses it as the interface between heterogeneous sensors, so that every sensor, including taxel arrays, estimates and renders the same contact field.

\paragraph{Cross-sensor signal translation}
Signal translation lets a model trained on one sensor run on another by converting signals between them.
Generative models trained on paired presses translate images between two camera-based sensors~\citep{rodriguez2024touch2touch} or between marker images converted from heterogeneous sensors, the latter to transfer force labels~\citep{chen2026genforce}.
Unpaired image translation removes the need for paired data, for example from simulated to real X-ray images~\citep{kang2024sim2xray}, but still learns one model for each pair of domains.
Other methods route translation through an explicit geometric intermediate, such as surface deformation meshes~\citep{zaielamri2024transferring} or depth images~\citep{rodriguez2025crosssensor}.
These intermediates are defined for each sensor: the mapping between two meshes is trained on paired simulated data, and T2D2 translates through depth without paired data but reprojects depth images with camera intrinsics, which restricts it to camera-based sensors~\citep{rodriguez2025crosssensor}.
Our contact field is defined over a domain shared by camera-based sensors and taxel arrays, so one renderer accepts the contact field predicted by any sensor.

\section{Method}
\label{sec:method}

\begin{table*}[t]
  \centering
  \caption{\textbf{Adaptation to unseen sensors on UniTac.}}
  \label{tab:main}
  \small
  \setlength{\tabcolsep}{4pt}
  \begin{tabular*}{\textwidth}{@{\extracolsep{\fill}}lccccccc@{}}
    \toprule
    & & \multicolumn{3}{c}{Contact error (mm) $\downarrow$} & \multicolumn{3}{c}{Frozen-classifier accuracy (\%) $\uparrow$} \\
    \cmidrule(lr){3-5}\cmidrule(l){6-8}
    Method & External data & $K{=}16$ & $K{=}64$ & $K{=}256$ & $K{=}16$ & $K{=}64$ & $K{=}256$ \\
    \midrule
    \multicolumn{8}{@{}l}{\textit{All four sensors}} \\
    HTT~\citep{bi2026htt} & 1.59M & 1.445\std{0.069} & 1.287\std{0.023} & 1.163\std{0.023} & 36.6\std{3.1} & 43.4\std{1.7} & 52.1\std{0.9} \\
    UniTac-VAE~\citep{hou2026unitacvae} & 0 & 1.455\std{0.057} & 1.205\std{0.025} & 1.019\std{0.022} & 36.0\std{3.7} & 42.5\std{1.9} & 48.8\std{0.9} \\
    ECF (ours) & 0 & \textbf{1.176\std{0.053}} & \textbf{0.991\std{0.035}} & \textbf{0.825\std{0.016}} & \textbf{45.1\std{5.2}} & \textbf{56.2\std{1.5}} & \textbf{64.4\std{1.0}} \\
    \midrule
    \multicolumn{8}{@{}l}{\textit{Camera-based sensors}} \\
    HTT~\citep{bi2026htt} & 1.59M & 1.563\std{0.079} & 1.470\std{0.031} & 1.353\std{0.009} & 35.9\std{4.4} & 40.3\std{1.4} & 46.2\std{1.0} \\
    T3~\citep{zhao2024t3} & 3.08M & \textbf{1.279\std{0.056}} & \textbf{1.062\std{0.019}} & \textbf{0.901\std{0.031}} & 40.1\std{5.0} & 55.1\std{2.7} & 65.6\std{1.7} \\
    AnyTouch~\citep{feng2025anytouch} & 2.48M & 1.343\std{0.072} & 1.098\std{0.029} & 0.949\std{0.036} & 42.6\std{3.1} & 51.9\std{2.7} & 63.9\std{2.5} \\
    UniTac-VAE~\citep{hou2026unitacvae} & 0 & 1.417\std{0.077} & 1.190\std{0.013} & 1.023\std{0.043} & 37.8\std{4.1} & 41.6\std{0.8} & 51.8\std{0.9} \\
    ECF (ours) & 0 & 1.299\std{0.087} & 1.084\std{0.041} & 0.905\std{0.039} & \textbf{43.0\std{6.6}} & \textbf{56.2\std{1.8}} & \textbf{65.8\std{1.2}} \\
    \midrule
    \multicolumn{8}{@{}l}{\textit{Taxel arrays}} \\
    HTT~\citep{bi2026htt} & 1.59M & 1.326\std{0.065} & 1.104\std{0.031} & 0.972\std{0.040} & 37.3\std{2.1} & 46.5\std{2.4} & 58.0\std{2.3} \\
    UniTac-VAE~\citep{hou2026unitacvae} & 0 & 1.493\std{0.039} & 1.219\std{0.038} & 1.016\std{0.014} & 34.2\std{3.4} & 43.4\std{3.1} & 45.7\std{2.5} \\
    ECF (ours) & 0 & \textbf{1.052\std{0.024}} & \textbf{0.899\std{0.030}} & \textbf{0.744\std{0.009}} & \textbf{47.2\std{3.8}} & \textbf{56.2\std{1.2}} & \textbf{62.9\std{0.7}} \\
    \bottomrule
  \end{tabular*}
  \par\vspace{4pt}
  \parbox{\textwidth}{\footnotesize Each unseen sensor is adapted with $K$ labeled contact points. Blocks average over all four held-out sensors, over the two camera-based ones, the only ones that T3 and AnyTouch can read, and over the two taxel arrays. External data: number of tactile samples used to pretrain each backbone, as stated in its paper; UniTac-VAE and ECF use none.}
\end{table*}

\subsection{Problem Formulation}
\label{sec:method-formulation}

Let $\mathcal{S}$ denote a set of heterogeneous tactile sensors.
Each sensor $s \in \mathcal{S}$ produces native signals $x_s \in \mathcal{X}_s$.
A camera-based sensor outputs an image $x_s \in \mathbb{R}^{H_s \times W_s \times C_s}$, and a taxel array outputs a three-axis force at each of its $P_s$ taxels, $x_s \in \mathbb{R}^{P_s \times 3}$, with the taxels arranged on an $h_s \times w_s$ grid.

We represent a contact as an explicit contact field $d:\Omega\to\mathbb{R}$ over a 2D domain $\Omega$ shared by all sensors in $\mathcal{S}$, which we sample on an $H \times W$ grid, $d \in \mathbb{R}^{H \times W}$.
In practice, $\Omega$ is a planar region of the contact surface in which the sensors of a benchmark are registered by their mounting geometry, such as a 40$\times$40~mm square around the common tool center point on UniTac; we use $H{=}W{=}50$, so each cell spans 0.8~mm there.
Each entry of $d$ records local surface deformation (e.g., normal indentation depth or surface displacement magnitude).
Each sensor $s$ learns its own pair of maps,
\begin{equation}
\label{eq:maps}
f_s : \mathcal{X}_s \to \mathbb{R}^{H \times W}, \qquad g_s : \mathbb{R}^{H \times W} \to \mathcal{X}_s,
\end{equation}
where the field estimator $f_s$ with parameters $\theta_s$ predicts a contact field from a native signal, and the renderer $g_s$ with parameters $\phi_s$ reconstructs a native signal from a contact field.
We train both maps on the labeled contacts of that sensor, $\mathcal{D}_s = \{(x_s^{(i)}, d^{(i)})\}_{i=1}^{N_s}$, each of which pairs a native signal of $s$ with the ground-truth contact field of the same contact.

\subsection{Field Estimator and Renderer}
\label{sec:method-modules}

Each field estimator $f_s$ is a convolutional network.
An image enters $f_s$ directly.
For a taxel array, we place the $P_s$ force vectors at their positions on the $h_s \times w_s$ grid and feed the resulting three-channel map to $f_s$.
On UniTac, this grid is 3$\times$3 for PapillArray and 6$\times$4 for Xela uSkin, following the physical arrangement of their taxels.
This layout lets convolutions relate neighboring taxels to neighboring locations of the contact field.
Each estimator maps its input to a 13$\times$13 feature map, by strided convolutions for images and by interpolation for taxel maps, and a convolutional head decodes this map to the $H \times W$ field.
We supervise its prediction $\hat{d}_s = f_s(x_s)$ with
\begin{equation}
\label{eq:field-loss}
\begin{split}
\mathcal{L}_{\mathrm{field}}(\hat{d}, d) = {}& \operatorname*{mean}_{p}\, \alpha_p \lvert \hat{d}_p - d_p \rvert \\
&+ \lambda \sum_{k \in \{x, y\}} \operatorname*{mean}_{p}\, \lvert \partial_k \hat{d}_p - \partial_k d_p \rvert,
\end{split}
\end{equation}
where $p$ indexes grid locations, $\alpha_p = \alpha$ if $d_p > \tau$ and $\alpha_p = 1$ otherwise, and $\partial_x, \partial_y$ are finite differences along the grid axes.
The weight $\alpha > 1$ emphasizes the contact region, which covers a small part of the grid, and the gradient term preserves the edges of the imprint.
The estimators of different sensors share no parameters, yet their outputs are interchangeable because every estimator is supervised on the same grid in the same physical unit.
Agreement across sensors comes from training every estimator toward the same label rather than from an explicit alignment loss between sensors.

The renderer $g_s$ encodes a contact field into a 13$\times$13 feature map and decodes it to the native signal.
It reads the predicted field rather than the internal features of $f_s$, so every source sensor presents it with the same kind of input, and it can render the contact field predicted by any sensor in $\mathcal{S}$.
During training, it outputs a reconstruction $\hat{x}_s = g_s(\mathrm{sg}[\hat{d}_s])$, where $\mathrm{sg}[\cdot]$ stops gradients.
The stop-gradient keeps reconstruction gradients out of $\theta_s$, so that $f_s$ learns from the contact field loss alone.
This keeps the predicted field a function of the contact alone, which is what the renderers and downstream models of other sensors expect.
For camera-based sensors, $g_s$ adds a learned static feature map to its decoder features, which captures the resting appearance of the sensor that the field does not describe.
For each sensor $s$, we minimize
\begin{equation}
\label{eq:sensor-loss}
\begin{split}
\mathcal{L}_s(\theta_s, \phi_s) = \mathbb{E}_{(x_s, d) \sim \mathcal{D}_s}\Big[&\mathcal{L}_{\mathrm{field}}\big(f_s(x_s), d\big) \\
&+ \mathcal{L}_{\mathrm{rec}}\big(g_s(\mathrm{sg}[f_s(x_s)]), x_s\big)\Big],
\end{split}
\end{equation}
where $\mathcal{L}_{\mathrm{rec}}$ is the L1 error of the reconstructed signal.

\subsection{Cross-Sensor Transfer}
\label{sec:method-transfer}

A downstream model trained on ground-truth contact fields, such as an object classifier, applies without retraining to the field $f_s(x_s)$ predicted by any sensor $s \in \mathcal{S}$.
Other perception models, such as pose or force estimators, take the native signals of a specific sensor $b$ as input.
To run such a model on sensor $a$, we compose the field estimator of $a$ with the renderer of $b$,
\begin{equation}
\label{eq:translation}
\hat{x}_{a \to b} = g_b\big(f_a(x_a)\big).
\end{equation}
Since $f_a$ and $g_b$ are trained on the data of their own sensors, this translation needs no paired signals of $a$ and $b$.

\subsection{Adaptation to a New Sensor}
\label{sec:method-new-sensor}

To add a new sensor $t$, we train $(\theta_t, \phi_t)$ with \Cref{eq:sensor-loss} on its labeled contacts $\mathcal{D}_t$, keeping all other sensors and downstream models fixed.
These models read the field predicted by $t$, which translates to and from any other sensor in $\mathcal{S}$.

\section{Experiments}
\label{sec:experiments}

Our experiments evaluate whether the contact field works as a common interface across sensors.
In \Cref{sec:main-results}, we adapt a sensor unseen during training from a few labeled contacts and verify that a classifier trained on the other sensors applies to it without retraining.
In \Cref{sec:exp-translation}, we translate signals between independently trained sensors and verify that the field estimated by one sensor can be rendered into the signal of another.
In \Cref{sec:ablation}, we ablate the design choices of ECF.

\subsection{Setup}
\label{sec:exp-setup}

\begin{table}[t]
  \centering
  \caption{\textbf{Translation between sensors.}}
  \label{tab:translation}
  \footnotesize
  \setlength{\tabcolsep}{3pt}
  \begin{tabular}{@{}lccc@{}}
    \toprule
    & \multicolumn{2}{c}{Touch2Touch} & GenForce \\
    \cmidrule(lr){2-3}\cmidrule(l){4-4}
    Method & Contact (mm) $\downarrow$ & Pose ($^\circ$) $\downarrow$ & Force (N) $\downarrow$ \\
    \midrule
    Touch2Touch~\citep{rodriguez2024touch2touch} & -- & 4.26 & -- \\
    GenForce~\citep{chen2026genforce} & -- & -- & 1.329 \\
    UniTac-VAE~\citep{hou2026unitacvae} & 1.280\std{0.045} & 6.28\std{2.25} & 1.349\std{0.223} \\
    ECF (ours) & \textbf{1.057\std{0.044}} & \textbf{3.03\std{0.17}} & \textbf{1.111\std{0.053}} \\
    \bottomrule
  \end{tabular}
  \par\vspace{4pt}
  \parbox{\columnwidth}{\footnotesize Results on unseen Touch2Touch tools and GenForce indenters. Pose and force: error of the target sensor's task model on translated signals; Touch2Touch and GenForce do not predict a contact field.}
\end{table}

\paragraph{Benchmarks}
We evaluate adaptation to unseen sensors on UniTac, which includes both camera-based sensors and taxel arrays, and cross-sensor translation on Touch2Touch and GenForce, which provide tool poses and contact forces for evaluating translated signals.
On UniTac~\citep{hou2026unitacvae}, we use 618 contact points on four objects at three force levels, recorded by GelSight Mini, DIGIT, PapillArray, and Xela uSkin; the contact field is normal indentation depth in millimeters.
On Touch2Touch~\citep{rodriguez2024touch2touch}, we use 2352 grasps of 12 tools, each recorded with GelSlim~\citep{taylor2022gelslim} sensors and with Soft Bubble~\citep{alspach2019softbubble} sensors at the same tool pose; the contact field is the depth by which the tool model at the recorded pose penetrates the sensor surface.
On GenForce~\citep{chen2026genforce}, 18 indenters are pressed at matched locations on five GelSight sensors with different marker patterns (Array-I, Array-II, Circle-I, Circle-II, and Diamond-I), which record marker images and forces but provide no ground-truth indentation depth.
To construct a proxy contact field in pixel units, we measure how far each surface marker moves under contact and interpolate those displacement magnitudes onto the $50\times 50$ grid with Gaussian smoothing.
As on the other two benchmarks, each sensor has its own estimator and renderer, which share no parameters with those of other sensors.

\paragraph{Adaptation}
On UniTac, we hold out one sensor at a time, train the other three sensors and a two-layer CNN classifier over the four objects on their ground-truth fields, and adapt the held-out sensor with $K \in \{16, 64, 256\}$ labeled contact points, with a fixed budget of 4800 optimization steps for every method.
We report contact error, the mean absolute error of the predicted field over the contact region where the ground-truth depth exceeds 0.5~mm, and the accuracy of the frozen classifier on the predicted field.
We compare with UniTac-VAE~\citep{hou2026unitacvae}, retrained on our splits, and with HTT~\citep{bi2026htt}, T3~\citep{zhao2024t3}, and AnyTouch~\citep{feng2025anytouch}, each pretrained on more than one million external tactile samples, which include GelSight Mini and DIGIT for T3 and AnyTouch and GelSight Mini and Xela for HTT; for these backbones, we freeze the pretrained weights and train a field decoder on their features from the $K$ labeled contact points with the same step budget.
T3 and AnyTouch accept only images, so we also average results over the two camera-based sensors and the two taxel arrays.

\begin{figure}[t]
  \centering
  \includegraphics[width=\columnwidth]{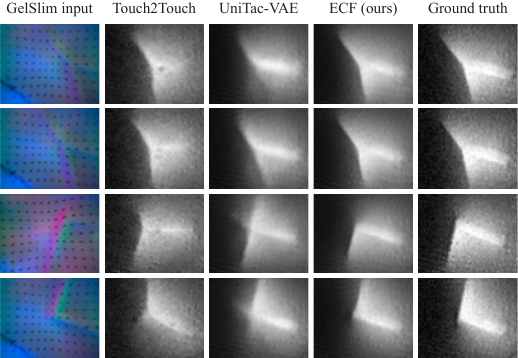}
  \caption{\textbf{Translation from GelSlim to Soft Bubble on unseen Touch2Touch tools.} Each row is one test grasp, and imprints in a row share one grey scale.}
  \label{fig:t2t-translation}
\end{figure}

\paragraph{Translation}
We train on 9 Touch2Touch tools and 11 GenForce indenters and test on the remaining 3 and 7.
We evaluate translated signals through downstream tasks on the target sensor: tool pose error on GelSlim translated to Soft Bubble from the official ICP evaluation of Touch2Touch, and force error averaged over translations from the other four sensors into one of them, Array-II, using a ResNet-18 force estimator trained on real Array-II signals.
ECF translates by applying the estimator of the source sensor and then the renderer of the target sensor, which never sees fields predicted by the source sensor during training.
We compare with UniTac-VAE and with the translation models proposed in Touch2Touch and GenForce, all scored by the same task models.

\paragraph{Implementation}
We standardize each sensor's inputs using its own training split, set $\alpha=2$, $\tau=0.5$ in the unit of the field, and $\lambda=1/8$, and train with Adam at learning rate $5 \times 10^{-4}$ and batch size 64 for 200 epochs on UniTac and 80 on Touch2Touch and GenForce.
\Cref{tab:main,tab:translation,tab:shared-latent} report the mean and standard deviation over three seeds.

\subsection{Adaptation to an Unseen Sensor}
\label{sec:main-results}

\Cref{tab:main} evaluates a held-out sensor adapted with $K$ labeled contact points on UniTac.
On the fields that ECF predicts for the held-out sensor, the frozen classifier reaches 64.4\% accuracy at $K{=}256$, against 52.1\% with HTT and 48.8\% with UniTac-VAE, and ECF has lower contact error and higher accuracy than both methods at every $K$.
With 64 labeled contact points, ECF already reaches a lower contact error than UniTac-VAE with 256 (0.99 against 1.02~mm).
Because every method passes its predicted field to the same classifier, which is trained only on ground-truth fields of the training sensors and applied to the new sensor unchanged, these results indicate that the explicit contact field serves as a common interface through which heterogeneous sensors share downstream models.

On the two camera-based sensors, ECF performs on par with T3 and AnyTouch without any external data, although both backbones pretrain on millions of tactile samples that include GelSight Mini and DIGIT: its accuracy is the highest at every $K$, and its contact error is close to that of T3 and below that of AnyTouch.
Since the contact field is defined by contact geometry, adapting to it requires no large-scale pretraining and, unlike T3 and AnyTouch, also applies to taxel arrays.
On the two taxel arrays, which T3 and AnyTouch cannot read, ECF also has the lowest contact error and the highest accuracy at every $K$, with 0.744~mm against 0.972~mm for HTT and 1.016~mm for UniTac-VAE at $K{=}256$.

\subsection{Translation between Sensors}
\label{sec:exp-translation}

\begin{figure}[t]
  \centering
  \includegraphics[width=\columnwidth]{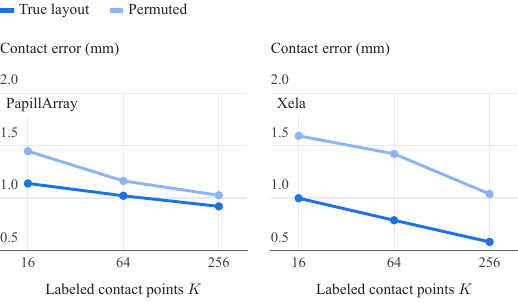}
  \caption{\textbf{Taxel layout.} Contact error on UniTac for the two taxel arrays, with the true taxel layout and with taxel positions shuffled by a fixed random permutation before forming the input grid. Permutation increases contact error on both arrays at every $K$, indicating that the field estimator exploits the spatial arrangement of the taxels on each array.}
  \label{fig:taxel}
\end{figure}

On unseen Touch2Touch tools, ECF reduces the pose error to 3.03$^\circ$, compared with 4.26$^\circ$ for Touch2Touch and 6.28$^\circ$ for UniTac-VAE (\Cref{tab:translation}).
Touch2Touch learns translation from paired GelSlim and Soft Bubble signals, whereas each sensor in ECF is trained only on its own signals and contact fields, indicating that the shared field suffices for translation between independently trained sensors.
ECF also has a lower contact error than UniTac-VAE (1.057 against 1.280~mm).
Qualitatively, Touch2Touch misses the deepest part of the imprint and UniTac-VAE blurs or duplicates the tool edge, while ECF recovers both (\Cref{fig:t2t-translation}).
UniTac-VAE passes geometry through a 64-dimensional code, which can lose such detail, whereas the contact field keeps it on the grid shared by all sensors.

On unseen GenForce indenters, ECF reduces the force error to 1.111~N, compared with 1.329~N for GenForce and 1.349~N for UniTac-VAE.
The force estimator is trained only on real Array-II signals and never sees translated ones, so its lower error on the signals that ECF renders indicates that translation through the shared field keeps the marker displacement from which the frozen estimator reads the contact force.

\subsection{Ablations}
\label{sec:ablation}

We ablate the design choices of ECF.
Prior methods align sensors to the latent space of a frozen depth autoencoder~\citep{hou2026unitacvae}.
Aligning ECF to such a pretrained latent space, so that all sensors decode their features through one frozen field decoder (\Cref{tab:shared-latent}), barely changes UniTac contact error (1.188 against 1.176~mm at $K{=}16$) but raises Touch2Touch pose error from 3.03$^\circ$ to 4.18$^\circ$, indicating that a pretrained latent space does not benefit adaptation and degrades translation.

\begin{table}[t]
  \centering
  \caption{\textbf{Ablation of a pretrained latent space.}}
  \label{tab:shared-latent}
  \footnotesize
  \setlength{\tabcolsep}{2.5pt}
  \begin{tabular}{@{}lcccc@{}}
    \toprule
    & \multicolumn{3}{c}{UniTac contact error (mm) $\downarrow$} & Touch2Touch \\
    \cmidrule(lr){2-4}\cmidrule(l){5-5}
    Method & $K{=}16$ & $K{=}64$ & $K{=}256$ & Pose ($^\circ$) $\downarrow$ \\
    \midrule
    ECF (ours) & \textbf{1.176\std{0.053}} & 0.991\std{0.035} & \textbf{0.825\std{0.016}} & \textbf{3.03\std{0.17}} \\
    Pretrained latent space & 1.188\std{0.008} & \textbf{0.980\std{0.026}} & 0.837\std{0.013} & 4.18\std{0.62} \\
    \bottomrule
  \end{tabular}
  \par\vspace{4pt}
  \parbox{\columnwidth}{\footnotesize Pretrained latent space: all sensors are aligned to the latent space of an autoencoder pretrained on contact fields and decode through its frozen decoder.}
\end{table}

For taxel arrays, the estimator relies on the spatial layout of the taxels (\Cref{fig:taxel}).
Permuting the taxel positions before forming the input grid raises contact error on both arrays at every $K$, for Xela at $K{=}64$ from 0.79 to 1.42~mm and for PapillArray at $K{=}16$ from 1.14 to 1.45~mm.
Permutation breaks the correspondence between neighboring taxels and neighboring field locations that the convolutions rely on.
Keeping the true layout is thus one reason a taxel array can estimate the contact field directly from its raw readings.

\section{Conclusion and Limitations}
\label{sec:conclusion}

We introduced ECF, a cross-sensor tactile representation in which each sensor independently estimates and renders a contact field over a shared 2D domain.
With this field as the common interface, ECF outperforms latent-space alignment when adapting unseen camera-based sensors and taxel arrays on UniTac, and paired translation models on Touch2Touch and GenForce.
On camera-based sensors, ECF also matches backbones pretrained on millions of external tactile samples while using none.
Because a new sensor only has to learn its own estimator and renderer, tactile models and datasets transfer across hardware and outlive any single sensor.

Our current formulation represents contact as a scalar field, capturing normal surface deformation while omitting tangential shear and incipient slip.
Extending the shared interface to vector-valued 3D surface displacement fields could incorporate shear under the same decoupled estimator and renderer structure, which we leave to future work.

We also plan to evaluate the contact field in closed-loop manipulation on a real robot, where a new sensor such as the Xense Photon is added from a few labeled contacts and a peg-in-hole insertion policy trained without its signals is applied to it unchanged.

\bibliographystyle{plainnat}
\bibliography{references}

\end{document}